\documentclass[twoside,11pt]{article}

\usepackage[preprint]{jmlr2e}

\usepackage{amsmath}

\usepackage[acronym]{glossaries}

\usepackage[inline]{enumitem}

\usepackage{xcolor}

\usepackage{siunitx}

\newacronym{ml}{ML}{machine learning}
\newacronym{pdp}{PDP}{partial dependence plot}
\newacronym{ice}{ICE}{individual conditional expectation}
\newacronym{ale}{ALE}{accumulated local effects}
\newacronym{cpp}{CPP}{ceteris paribus plot}
\newacronym{lpdp}{l-PDP}{local partial dependence plot}
\newacronym{lice}{l-ICE}{local individual conditional expectation}
\newacronym{mplot}{M-Plot}{marginal plot}
\newacronym{mpdp}{m-PDP}{marginal partial dependence plot}
\newacronym{mice}{m-ICE}{marginal individual conditional expectation}
\newacronym{mcpp}{m-CPP}{marginal ceteris paribus plot}
\newacronym{kde}{KDE}{kernel density estimation}
\newacronym{pdf}{PDF}{probability density function}
\newacronym{knn}{$k$NN}{$k$-nearest neighbors}
\newacronym{mlp}{MLP}{multilayer perceptron}
\newacronym{dkde}{DKDE}{discrete kernel density estimation}
\newacronym{hpo}{HPO}{hyperparameter optimization}
\newacronym{cv}{CV}{cross--validation}

\DeclareMathOperator{\mtpdp}{PDP}
\DeclareMathOperator{\mtice}{ICE}
\DeclareMathOperator{\mtcpp}{CPP}
\DeclareMathOperator{\mtlpdp}{l\text{-}PDP}
\DeclareMathOperator{\mtmpdp}{m\text{-}PDP}

\ShortHeadings
  {Distribution-Aware Feature Response Explanations}
  {Paris-Uhryn, Martínez-Muñoz and Alaíz}
\firstpageno{1}

\begin{document}


\title{Distribution-Aware Feature Response Explanations}

\author{%
    \name Javier Paris-Uhryn\textsuperscript{1,2} \email javier.paris@cunef.edu \\
    \name Gonzalo Martínez-Muñoz\textsuperscript{2} \email gonzalo.martinez@uam.es \\
    \name Carlos M. Alaíz\textsuperscript{2} \email carlos.alaiz@uam.es \\[0.5ex]
    \addr \textsuperscript{1}Departamento de Métodos Cuantitativos, CUNEF Universidad\\
       Calle Almansa, 101, 28040 Madrid, Spain\\
    \addr \textsuperscript{2}Departamento de Ingeniería Informática, Universidad Autónoma de Madrid\\
       Calle Francisco Tomás y Valiente, 11, 28049 Madrid, Spain
}

\maketitle


\begin{abstract}

Understanding the predictions of a machine learning model can be critical in areas 
where accountability and transparency are required.
Many techniques aim to explain the predictions of black-box models.
One family is that of model-agnostic, post-hoc feature response profiles, which describe how the model output changes with the input features, with well-known techniques such as the partial dependence plot (PDP) or the individual conditional expectation (ICE).
However, when features are correlated, PDP evaluates the model on out-of-distribution points, which can make the explanations misleading.
This work proposes the local partial dependence plot (l-PDP), a novel technique that uses kernel density estimation to generate a distribution-aware locality. 
Combined with existing feature response profile techniques, this approach provides more realistic and reliable feature explanations.
It avoids some previous limitations such as feature dependence, and enables studying the feature response as a statistical distribution rather than a single summary value.
Extensions are also proposed to handle classification tasks and to visualize categorical features for PDP and l-PDP.
This paper discusses the theoretical strengths and limitations of PDP and l-PDP.
Experiments on simulated and real-world datasets illustrate how the proposed approach improves clarity and reliability over previous methods.
\end{abstract}




\section{Introduction}
\label{sec:intro}


\Gls{ml} has become an indispensable tool in numerous scientific and industrial fields
due to its versatility and its ability to predict outcomes across multiple scenarios.
However, as models grow both in data volume and in structural complexity, a new issue arises: the difficulty of interpreting the internal mechanisms used to generate their predictions.
This challenge may not be critical in certain domains where predictions matter more than interpretation.
Nevertheless, in many applications ---such as medical diagnosis, credit scoring, or autonomous driving--- models must be understood and trusted due to legal requirements or ethical considerations~\citep{rudin2019}.
Moreover, interpreting \gls{ml} models can yield valuable insights regarding the relationships between features and outcomes \citep{breiman2001}.


To address model interpretability, two general approaches can be applied \citep{lipton2018}.
The first one involves the use of inherently interpretable models such as linear models or decision trees.
The second approach focuses on developing external tools that provide information regarding a given model and its predictions.
These techniques, commonly referred to as post-hoc explanation methods, focus on providing explanations of the decisions of the model, without affecting or altering its structure or training process.
Although these techniques do not increase the interpretability of models per se, they facilitate understanding their results.
Accordingly, the research community has made significant efforts to develop this family of methods~\citep{molnar2025}.


Among post-hoc methods, one of the most widely used model-agnostic explainability techniques is the \gls{pdp}, proposed by~\citet{friedman2001}.
\gls{pdp} shows the dependence of the prediction of a model on a specific subset of features by marginalizing out the influence of all other features.
This technique helps in the interpretation of complex models by visualizing in a plot how the predictions change as the selected features vary.
Note that each of the individual prediction lines that \gls{pdp} averages corresponds to an \gls{ice} curve~\citep{goldstein2015}, also called \gls{cpp}~\citep{kuzba2019}.
Unlike the global \gls{pdp}, \gls{cpp} is a local method, as it explains the prediction for a single instance.
The group of these lines, one for each data instance, generates \gls{ice} plots, which provide a view of the dispersion of the predictions.
These methods are widely used, and several variations have been proposed in the literature.
They include measures of feature importance~\citep{greenwell2018}, comparisons of \gls{pdp} lines marginalized over different features~\citep{gromping2020, hurley2020}, and complete visualization tools~\citep{hurley2022}.


It is relevant to notice that \gls{pdp}, \gls{ice} and \gls{cpp} are only reliable under the strong assumption that the features of interest are independent of the remaining features~\citep{friedman2001,apley2020,molnar2022}.
Indeed, they are based on the generation of predictions over virtual data instances that may not be realistic if strong feature relations exist. In these cases, the final plots can provide misleading interpretations.
The literature proposes some alternatives to avoid this independence assumption.
\Gls{mplot} and \gls{ale}~\citep{apley2020} are techniques that divide the feature space in order to generate virtual data instances that are closer to actual realizations.
However, these techniques, although useful, have several issues that may make them suboptimal for feature response explanations.
\Gls{mplot} produces discontinuous outcomes, \gls{ale} tackles feature effect rather than feature response, and they both are unreliable in underrepresented regions.


In this work, we propose the \gls{lpdp}, a novel technique to explain the feature response of a model that addresses the previously described limitations by leveraging kernel density estimation.
In addition, the proposed method provides a holistic plot that also shows the dispersion of the predictions and a measure of the reliability of the estimated response.
This provides a complete view of the model outputs to the user, whereas previous approaches show only partial information.
Furthermore, two extensions are proposed that can also be applied to existing methods.
The first one explains the model prediction in classification tasks by visualizing the probability of the model for each class with respect to the variables of interest.
The second one visualizes the model prediction for categorical features.
Theoretical and empirical analyses are carried out that support the validity of the proposed technique.


The rest of the paper is organized as follows.
Section~\ref{sec:sota} formalizes feature response explanations, reviews \gls{pdp}, \gls{ice} and their marginal variants, and illustrates their limitations with a set of synthetic examples.
Section~\ref{sec:lpdp} presents the proposed \gls{lpdp} and the choice of its kernel, compares it with the previous methods on the same synthetic examples, and introduces the extensions to classification tasks and to cyclical and categorical features.
Section~\ref{sec:experiments} compares \gls{pdp} and \gls{lpdp} on two real-world datasets: \texttt{bike-sharing} and \texttt{penguins}.
Section~\ref{sec:conclusions} summarizes the main conclusions of this work.


\section{Background on Feature Response Explanations}
\label{sec:sota}



Consider a supervised machine learning model
\(\hat{f}: \mathbb{R}^d \to \mathbb{R}\),
fitted on a \(d\)-dimensional training dataset
\(\mathcal{D} = \{(\mathbf{x}^{(i)}, y^{(i)})\}_{i=1}^N\).
For classification problems, we assume that
\(\hat{f}(\mathbf{x})\) represents the predicted
probability of a selected class.
Let \(\mathbf{X}\) denote the random feature vector,
with \(\mathbf{x}\) representing a particular realization---throughout this paper, uppercase letters such as \(\mathbf{X}\) denote random variables, and lowercase letters such as \(\mathbf{x}\) denote their realizations.
Let \(S \subseteq \{1,\dotsc,d\}\) denote the index set
of features of interest, and let
\(C = \{1,\ldots,d\} \setminus S\) be its complement.
The corresponding feature subvectors are denoted by
\(\mathbf{x}_S\) and \(\mathbf{x}_C\), respectively.
By a slight abuse of notation, we write
\(\hat{f}(\mathbf{x}_S,\mathbf{x}_C)\) to denote
the model prediction evaluated using both feature subsets.


We consider the main goal of a feature response explanation technique to be the description of the distribution of the predictions of the model given a specific value for a relevant subset of features.
This could be defined mathematically with the conditional distribution
\begin{equation}
    \label{eq:def:exp}
    \mathcal{Y}_{\mathbf{x}_S}
    \sim
    \hat{f}(\mathbf{X}_S,\mathbf{X}_C) \mid \mathbf{X}_S = \mathbf{x}_S
    \enspace .
\end{equation}
\Acrlong{pdp}~\citep{friedman2001} is usually read as a description of this distribution~\eqref{eq:def:exp} by its expected value
\begin{equation*}
    \mathbb{E}[\mathcal{Y}_{\mathbf{x}_S}]
    =
    \int_{\mathbf{X}_C} \hat{f}(\mathbf{x}_S, \mathbf{x}_C) p(\mathbf{x}_C \mid \mathbf{x}_S) d\mathbf{x}_C
    \enspace .
\end{equation*}
However, \citet{friedman2001} defines \gls{pdp} with the marginal distribution of \(\mathbf{X}_C\) instead of the conditional one, and both coincide only when the features in \(S\) and \(C\) are independent:
\begin{equation*}
    \mathbf{X}_S \perp \mathbf{X}_C
    \implies
    \mathbb{E}[\mathcal{Y}_{\mathbf{x}_S}]
    =
    \int_{\mathbf{X}_C} \hat{f}(\mathbf{x}_S, \mathbf{x}_C) p(\mathbf{x}_C) d\mathbf{x}_C
    \enspace ,
\end{equation*}
which in practice is approximated by averaging over the available data instances
\begin{equation}
\label{eq:practice:pdp}
    \mtpdp{}_{\hat{f},S}(\mathbf{x}_S)
    =
    \frac{1}{N} \sum_{i=1}^{N} \hat{f}(\mathbf{x}_S, \mathbf{x}_{C}^{(i)})
    \enspace ,
\end{equation}
that describes the marginal expectation.


\Gls{pdp} is the average of the individual predictions \(\hat{f}(\mathbf{x}_S, \mathbf{x}_C^{(i)})\) for each data instance \(\mathbf{x}^{(i)}\) for \(i \in \{1,...,N\}\).
Studying each of these profiles independently for every value of \(i\) was later defined as the \acrfull{cpp} method~\citep{kuzba2019}.
\Gls{cpp} represents the prediction of the model for a given \(\mathbf{x}_C\) when varying the features in $S$
\begin{equation*}
    \mtcpp_{\hat{f},S,\mathbf{x}_C}(\mathbf{x}_S) =
    \hat{f}(\mathbf{x}_S, \mathbf{x}_{C})
    \enspace .
\end{equation*}


Another well-known method that displays the $N$ \gls{cpp} lines together is \gls{ice}~\citep{goldstein2015}.
This is a way of visualizing the distribution $\mathcal{Y}_{\mathbf{x}_S}$
\begin{equation*}
    \mtice_{\hat{f},S}(\mathbf{x}_S)
    =
    \{ \mtcpp_{\hat{f},S,\mathbf{x}_C^{(i)}}(\mathbf{x}_S) \}_{i = 1}^N
    \enspace .
\end{equation*}
Therefore, \gls{pdp} can be defined alternatively as the average of the \gls{ice} curves (or \gls{cpp} lines).
In this sense, both methods assume not only that $\mathcal{D}$ is a representative sample of the data space ---a standard assumption--- but also that
\begin{equation}
    \label{eq:theory:iid}
    \mtice_{\hat{f},S}(\mathbf{x}_S)
    =
    \left \{ \hat{f}(\mathbf{x}_S, \mathbf{x}_{C}^{(i)}) \right \}_{i = 1}^N
    \overset{\text{iid}}{\sim}
    \mathcal{Y}_{\mathbf{x}_S}
    \enspace ,
\end{equation}
which is a major limitation when \(\mathbf{X}_S \not \perp \mathbf{X}_C\) ---a shortcoming already identified in the literature \citep{friedman2001,molnar2022}.
In particular, this hypothesis generally fails when $\mathbf{X}_C$ and $\mathbf{X}_S$ are dependent, since it assumes that every possible value of the pair \((\mathbf{x}_S,\mathbf{x}_C^{(i)})\) is an independent realization of the underlying data distribution, without considering whether those instances are jointly realistic.
This can lead to potentially unreliable and misleading results, as we will demonstrate later on.
Nevertheless, if $\mathbf{X}_S \perp \mathbf{X}_C$, then $p(\mathbf{x}_C | \mathbf{x}_S) = p(\mathbf{x}_C)$ and the hypothesis of \eqref{eq:theory:iid} is trivially fulfilled for a representative population.


It is worth mentioning that \gls{ale}~\citep{apley2020} proposes a way to mitigate the effect of dependent features by binning the data.
Specifically, this method divides the feature space in $S$ into disjoint sub-regions $R_j$ for \(j \in \{1,...,J\}\), assuming that $\mathbf{X}_C \perp \mathbf{X}_S$ is fulfilled inside each of these regions.
Note that \gls{ale} focuses on describing feature effects ---measuring changes in the prediction in relation to the relevant features--- instead of the expected output and its distribution, which are the object of this work.
This binning strategy could also be applied to \gls{pdp} to produce
\begin{equation*}
    \mtmpdp_{\hat{f},R}(\mathbf{x}_S)
    = \frac{1}{\bigl\lvert \{ i : \mathbf{x}_S^{(i)} \in R(\mathbf{x}_S) \} \bigr\rvert} \sum_{i \,:\, \mathbf{x}_S^{(i)} \in R(\mathbf{x}_S)} \hat{f}\bigl(\mathbf{x}_S, \mathbf{x}_C^{(i)}\bigr)
    \enspace ,
\end{equation*}
where \(R(\mathbf{x}_S)\) denotes the region \(R_j\) that contains \(\mathbf{x}_S\).
This definition can also be extended to \gls{cpp} and \gls{ice} to obtain variants \gls{mcpp} and \gls{mice}.


The main disadvantage of these methods is that they are defined bin-wise and they generate discontinuous results that are hard to interpret near region boundaries. In addition, when data are not uniformly distributed,  the mean can be unreliable in regions with few data points.
In fact, this technique is ill-defined for empty bins, thus requiring the regions to be wider over non-support areas.



To illustrate the described methods, consider a toy model \(g\) that predicts a value based on two features \(X_1\) and \(X_2\), using the model defined by the closed-form expression
\begin{equation}
    \label{eq:exp:toy:f}
    g(x_1, x_2) = \sin(x_1) + x_2
    \enspace .
\end{equation}
A synthetic dataset consisting of \num{750} randomly generated points with uniform distribution within the domain \(X_1 \in [-\pi, \pi]\) and \(X_2 \in [-\pi, \pi]\) is used to evaluate the different techniques.
The variables \(X_1\) and \(X_2\) are independent and uniformly distributed.
Note that the experiment presented uses the closed-form model $g$ for visualization purposes.
It is not trying to fit any model, nor to predict a value.


\begin{figure}[t]
    \centering
    \includegraphics[width=0.9\linewidth]{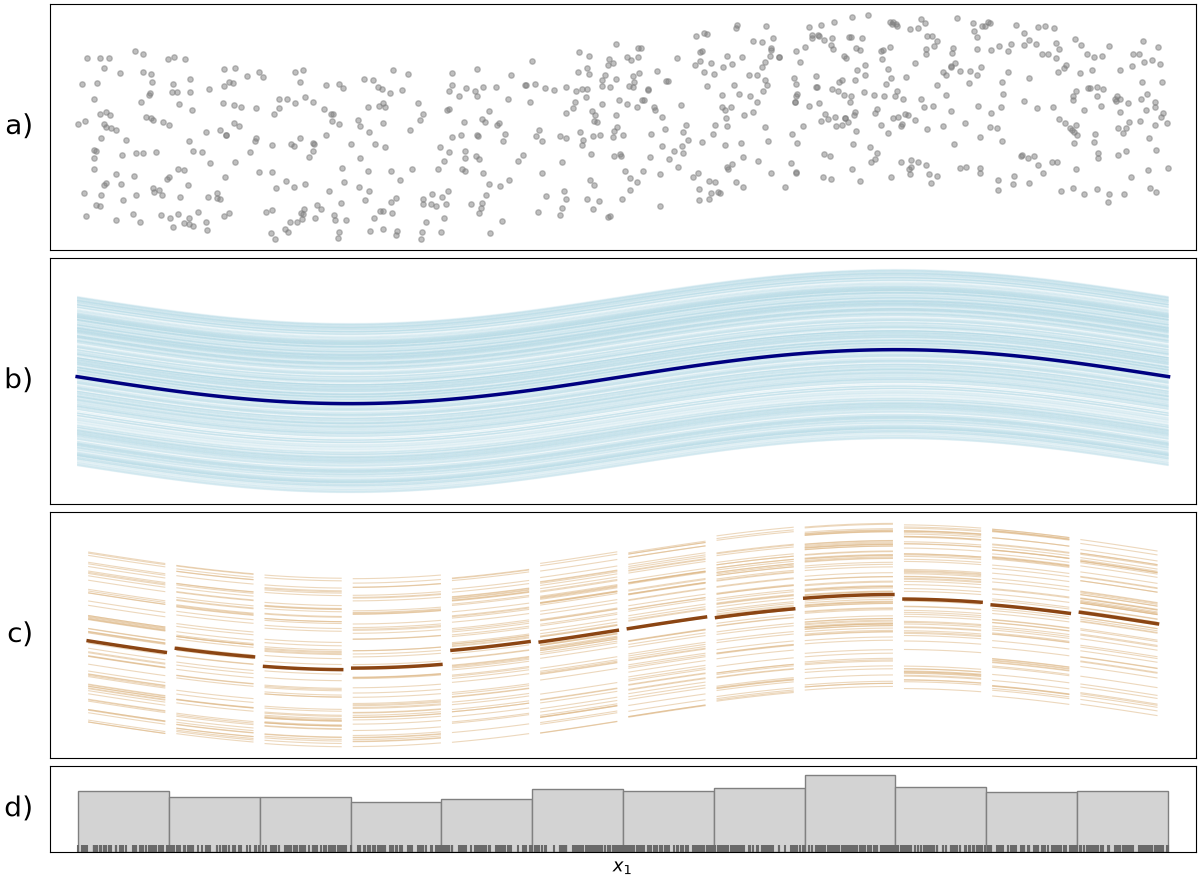}
    \caption{
    Feature response explanations with toy synthetic dataset for model $g$ \eqref{eq:exp:toy:f}:
    a) Predicted values from the model \(g\) as a function of \(X_1\).
    b) \gls{ice} curves (light blue); \gls{pdp} line (dark blue).
    c) \gls{mice} curves (light brown);  \gls{mpdp} line (dark brown).
    d) Histogram and data distribution over the \(X_1\) space.
    }
    \label{fig:toy:uniform}
\end{figure}


Figure~\ref{fig:toy:uniform} shows results of the methodologies previously explained for model \eqref{eq:exp:toy:f}, considering \(\mathbf{X}_S = \{X_1\}\) and \(\mathbf{X}_C = \{X_2\}\).
No axis units are shown in these plots as at this point a qualitative analysis is carried out.
More specifically:
\begin{itemize}
    \item The upper row shows the predictions of the model for each instance in the dataset. By construction, an approximately uniform vertical distribution of the points can be observed for every given $X_1$ value.
    \item In the second row, the \gls{pdp} method (dark blue) and the \gls{ice} lines (light blue) are shown. \gls{pdp} clearly explains $\mathbb{E}\left[\mathcal{Y}_{\mathbf{x}_S}\right]$ for each value of $\mathbf{x}_S$, as the independence hypothesis is satisfied in this example.
    Moreover, the \gls{ice} lines are parallel to each other, as there is no interaction between $S$ and $C$ in $g$.
    In addition, \gls{ice} lines explain distribution $\mathcal{Y}_{\mathbf{x}_S}$ in a quite consistent manner.
    \item The third row plots the marginal techniques: \gls{mpdp} and \gls{mice}.
    As expected, the \gls{mpdp} line is not continuous, as the set of averaged instances changes at each bin boundary, which reduces its interpretability.
    \item The bottom row shows the data histogram and exact locations in $X_1$ of the data points.
\end{itemize}



This toy example shows how the \gls{pdp} and \gls{ice} methods (and their marginal local variants) manage to provide sensible explanations in this specific scenario.
However, the applicability of these techniques can present several limitations related to the underlying data distribution.
Next, three scenarios are evaluated in which the resulting explanation can be made more accurate and reliable.
In particular:
\begin{enumerate}
    \item The features in the complementary set \(C\) do not follow uniform distributions: \(\mathbf{X}_C \not \sim \mathcal{U}\).
    \item The features of interest \(S\) are not drawn from uniform distributions: \(\mathbf{X}_S \not \sim \mathcal{U}\).
    \item Some features in \(S\) are not independent of some features in \(C\): \(\mathbf{X}_S \not \perp \mathbf{X}_C\).
\end{enumerate}
It is important to note that these characteristics are neither mutually exclusive nor binary, as they can occur in different degrees.


To illustrate these underlying scenarios, the previous explainability methods are applied on three synthetic datasets, each designed to present one of the above distributions, using the same toy model defined above in~\eqref{eq:exp:toy:f}.
All three datasets are generated with \num{750} instances with \(x_1, x_2 \in [-\pi, \pi]\), built from two distributions: the uniform \(\mathcal{U}(-\pi, \pi)\) and a zero-mean normal truncated to \([-\pi, \pi]\), \(\mathcal{N}_{[-\pi,\pi]}(0, \sigma^2)\), where out-of-range samples are redrawn rather than clipped.
In the first dataset, \textit{Non-uniform \(x_2\)}, \(X_1 \sim \mathcal{U}(-\pi, \pi)\) and \(X_2 \sim \mathcal{N}_{[-\pi,\pi]}(0, \sigma^2)\) with \(\sigma = \pi/2\).
The second dataset, \textit{Non-uniform \(x_1\)}: \(X_1 \sim \mathcal{N}_{[-\pi,\pi]}(0, \sigma^2)\) with \(\sigma = \pi/2\), and \(X_2 \sim \mathcal{U}(-\pi,\pi)\).
The last dataset, \textit{Correlation}, has \(X_1 \sim \mathcal{U}(-\pi, \pi)\), and each \(x_2^{(i)}\) is drawn from a uniform band of half-width \(\pi/2\) around \(x_1^{(i)}\), cut at the domain bounds:
\(x_2^{(i)} \sim \mathcal{U}\bigl(\max(-\pi, x_1^{(i)} - \pi/2),\, \min(\pi, x_1^{(i)} + \pi/2)\bigr)\).
Thus every instance satisfies \(|x_2^{(i)} - x_1^{(i)}| \le \pi/2\), one quarter of the range of $X_2$.
This introduces a strong correlation between \(X_1\) and \(X_2\) and leaves the rest of the feature space empty.
These synthetic datasets are used only to compare the different explanation methods.


\begin{figure}[t]
    \centering
    \includegraphics[width=0.9\linewidth]{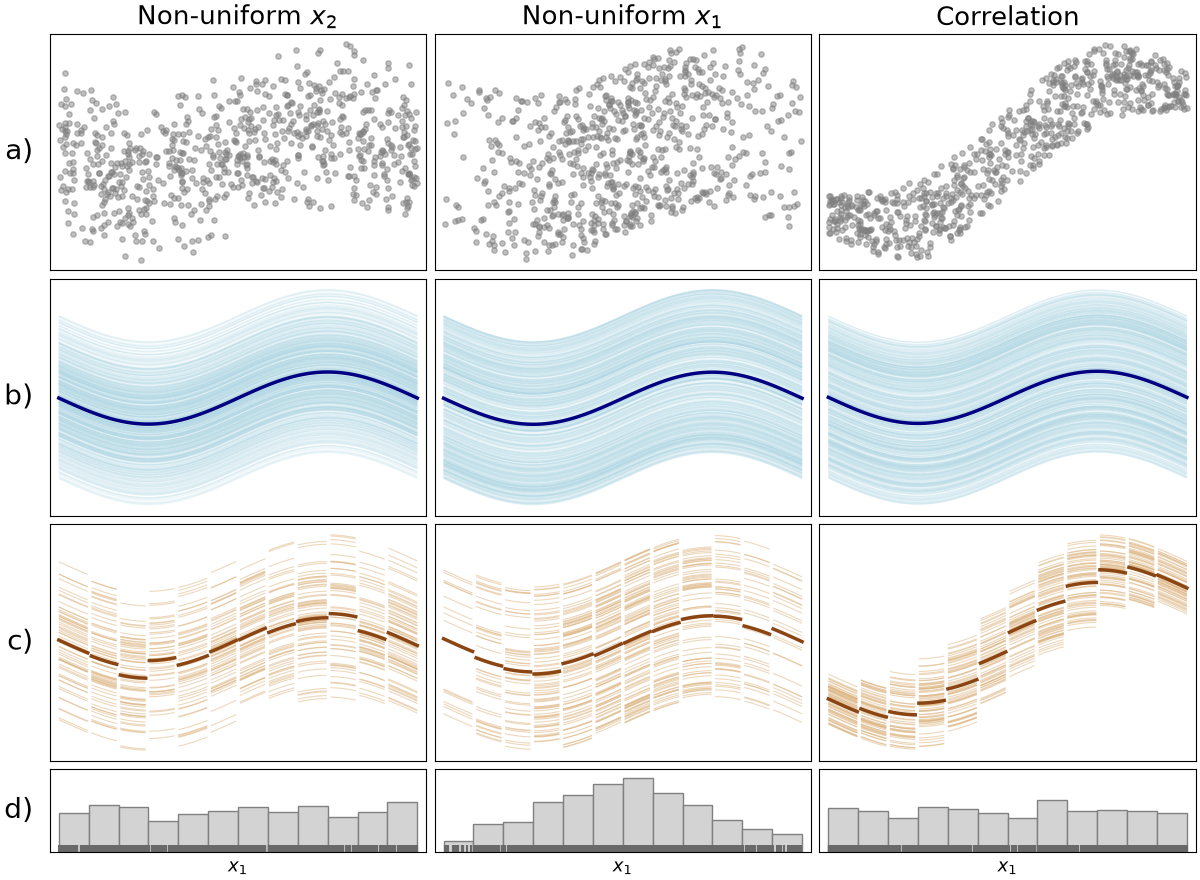}
    \caption{
    Feature response explanations with non-uniform synthetic datasets for model $g$ \eqref{eq:exp:toy:f}:
    a) Predicted values from the model \(g\) as a function of \(X_1\).
    b) \gls{ice} curves (light blue); \gls{pdp} line (dark blue).
    c) \gls{mice} curves (light brown);  \gls{mpdp} line (dark brown).
    d) Histogram and data distribution over the \(X_1\) space.
    }
    \label{fig:toy:non_uniform}
\end{figure}


The results are shown in Figure~\ref{fig:toy:non_uniform} following the same order of plots as those of Figure~\ref{fig:toy:uniform}: data points in the top row, \gls{pdp} and \gls{ice} in the second row and \gls{mpdp} and \gls{mice} in the third row.
In particular:
\begin{itemize}
    \item The first column of Figure~\ref{fig:toy:non_uniform} presents the results for the \textit{Non-uniform \(x_2\)} dataset.
    In this scenario, a lower standard deviation of $\mathbf{X}_C$ also decreases the variance of $\mathcal{Y}_{\mathbf{x}_S}$.
This effect does not directly affect the result of \gls{pdp}, as the expected average value remains the same. However, it must also be acknowledged that this method cannot represent such relevant information. On the other hand, \gls{ice} does illustrate this variance quite accurately. The methods \gls{mpdp} and \gls{mice} produce results similar to \gls{pdp} and \gls{ice} with less clear interpretability due to the staggered lines.
    \item This limitation of the binning methods is exacerbated when few data are available for a bin, as shown in the results for \textit{Non-uniform $x_1$} (Figure~\ref{fig:toy:non_uniform}).
    In regions with very sparse data, \gls{mpdp} and \gls{mice} methods produce volatile explanations that can be highly misleading.
None of these methods quantifies the reliability of the estimates.
    \item
    The main limitation of \gls{pdp} and \gls{ice} arises when the independence assumption is not satisfied. This limitation can be seen in the dataset \textit{Correlation}, shown in the third column of Figure~\ref{fig:toy:non_uniform}.
    As can be observed, the outcome of \gls{pdp} and \gls{ice} is  not affected at all by this dependency, resulting in inconsistent explanations.
    This is due to the fact that \gls{pdp} and \gls{ice} are calculated for each pair $(\mathbf{x}_S, \mathbf{x}_C)$ independently of the relationship between $\mathbf{X}_S$ and $\mathbf{X}_C$.
    On the other hand, the locality of the data used by \gls{mpdp} and \gls{mice} is able to capture the actual distribution (third row), as it reduces the influence of unrealistic data points in the computation. Nevertheless, the resulting explanation lacks smoothness and becomes difficult to interpret near region limits.
\end{itemize}


The issues identified in this toy example can be summarized as follows:
\begin{enumerate*}[label=(\roman*)]
    \item \label{IssueMean} relying only on the expected output $\mathbb{E}[\mathcal{Y}_{\mathbf{x}_S}]$, as \gls{pdp}-based methods do, hides relevant information regarding the distribution of the predictions of the model;
    \item \label{IssueUnderrep} none of the approaches informs about unreliable results when there are underrepresented regions along the feature space; and
    \item \label{IssueLocality} the lack of locality of \gls{pdp} and \gls{ice} may lead to unrealistic results when feature dependency exists.
\end{enumerate*}

Our proposal mitigates these issues by, first, employing a kernel-based approach to enforce locality without losing smoothness to handle issue \ref{IssueLocality} above. Second, for issue \ref{IssueUnderrep}, we propose to use two visual approaches (line thickness and data distribution) to indicate the sample size of the data involved in the calculations. Finally, the proposed visualization tool provides a visual indicator of the dispersion of the estimation to tackle issue \ref{IssueMean}.


\section{Kernel-Based Locality Approach}
\label{sec:lpdp}

\Gls{pdp} relies on the approximation in~\eqref{eq:practice:pdp}, which involves the implicit independence assumption $p(\mathbf{x}_C) = p(\mathbf{x}_C \mid \mathbf{x}_S)$.
As an alternative, we propose a new approach, \acrfull{lpdp}, based on estimating directly the expression
\begin{equation}
    \label{eq:theory:expectancy:conditional}
    \mathbb{E}[\mathcal{Y}_{\mathbf{x}_S}] =
    \mathbb{E}[\hat{f}(\mathbf{X}_S, \mathbf{X}_C) \mid \mathbf{X}_S =
    \mathbf{x}_S] =  \int_{\mathbf{X}_C} \hat{f}(\mathbf{x}_S, \mathbf{x}_C) p(\mathbf{x}_C \mid \mathbf{x}_S) d\mathbf{x}_C
    \enspace ,
\end{equation}
by approximating the conditional probability density $p(\mathbf{x}_C \mid \mathbf{x}_S)$ via \acrfull{kde}~\citep{silverman1986}.
\Gls{kde} is a widely used statistical method to approximate the density of a random variable from a population sample using a kernel function.

As shown in Appendix~\ref{sec:appendix:pdp_as_kde}, \gls{pdp} can be seen as a \gls{kde} whose kernel factorizes between $S$ and $C$.
We keep this structure, but with a local kernel on $S$:
\begin{equation}
    \label{eq:prob_c_s}
    p( \mathbf{X} = \mathbf{x} )
    =
    p( \mathbf{X}_C = \mathbf{x}_C , \mathbf{X}_S = \mathbf{x}_S)
    \approx
    \frac{1}{N} \sum_{i=1}^{N} K_{\mathbf{H}_S}(\mathbf{x}_S, \mathbf{x}_S^{(i)}) \cdot K_{\mathbf{H}_C}(\mathbf{x}_C, \mathbf{x}_C^{(i)})
    \enspace .
\end{equation}
Note that this factorization does not imply independence between $\mathbf{X}_S$ and $\mathbf{X}_C$~\citep{scott1992}.
In \gls{pdp}, independence comes instead from the constant kernel on $S$: every instance gets the same weight, whatever the value of $\mathbf{x}_S$.

As in \gls{pdp}, only the values present in the dataset are considered for the features in $C$. This is equivalent to setting the kernel of \(\mathbf{x}_C\) to \(K_{\mathbf{H}_C} = \delta\), the Dirac delta function, defined as \(\delta(a,b) = \delta(a-b)\).
Using the \gls{kde} approximation of \eqref{eq:prob_c_s} with this consideration, the marginal distribution is estimated as:
\begin{align*}
    p( \mathbf{x}_S )
    = \int_{\mathbf{X}_C} p(\mathbf{x}_C, \mathbf{x}_S) \, d\mathbf{x}_C
    &\approx \int_{\mathbf{X}_C} \frac{1}{N} \sum_{i=1}^{N} K_{\mathbf{H}_S}(\mathbf{x}_S, \mathbf{x}_S^{(i)}) \cdot \delta(\mathbf{x}_C, \mathbf{x}_C^{(i)}) \, d\mathbf{x}_C \\
    &= \frac{1}{N} \sum_{i=1}^{N} K_{\mathbf{H}_S}(\mathbf{x}_S, \mathbf{x}_S^{(i)})
    \enspace ,
\end{align*}
and the conditional distribution is
\begin{equation*}
    p( \mathbf{x}_C \mid \mathbf{x}_S ) = \frac{p( \mathbf{x}_C , \mathbf{x}_S )}{p( \mathbf{x}_S )} \approx \frac{\sum_{i=1}^{N} K_{\mathbf{H}_S}(\mathbf{x}_S, \mathbf{x}_S^{(i)}) \delta(\mathbf{x}_C, \mathbf{x}_C^{(i)})}{\sum_{i=1}^{N} K_{\mathbf{H}_S}(\mathbf{x}_S, \mathbf{x}_S^{(i)})}
    \enspace .
\end{equation*}
Substituting this estimate into~\eqref{eq:theory:expectancy:conditional} gives
\begin{align*}
    \mathbb{E}[\hat{f}(\mathbf{X}_S, \mathbf{X}_C) \mid \mathbf{X}_S = \mathbf{x}_S] &= \int_{\mathbf{X}_C} \hat{f}(\mathbf{x}_S, \mathbf{x}_C) p(\mathbf{x}_C \mid \mathbf{x}_S) d\mathbf{x}_C \\
    &\approx \int_{\mathbf{X}_C} \hat{f}(\mathbf{x}_S, \mathbf{x}_C) \frac{\sum_{i=1}^{N} K_{\mathbf{H}_S}(\mathbf{x}_S, \mathbf{x}_S^{(i)}) \cdot \delta(\mathbf{x}_C, \mathbf{x}_C^{(i)})}{\sum_{i=1}^{N} K_{\mathbf{H}_S}(\mathbf{x}_S, \mathbf{x}_S^{(i)})} d\mathbf{x}_C \\
    &= \frac{\sum_{i=1}^{N} \hat{f}(\mathbf{x}_S, \mathbf{x}_C^{(i)}) \cdot K_{\mathbf{H}_S}(\mathbf{x}_S, \mathbf{x}_S^{(i)})}{\sum_{i=1}^{N} K_{\mathbf{H}_S}(\mathbf{x}_S, \mathbf{x}_S^{(i)})}
    \enspace .
\end{align*}
Therefore, \gls{lpdp} is formally defined as
\begin{equation}
    \label{eq:def:lpdp}
    \mtlpdp_{\hat{f},S}(\mathbf{x}_S) =
    \frac{\sum_{i=1}^{N} \hat{f}(\mathbf{x}_S, \mathbf{x}_C^{(i)}) \cdot K_{\mathbf{H}_S}(\mathbf{x}_S, \mathbf{x}_S^{(i)})}{\sum_{i=1}^{N} K_{\mathbf{H}_S}(\mathbf{x}_S, \mathbf{x}_S^{(i)})}
    \enspace .
\end{equation}

In addition, for each value \(\mathbf{x}_S\), \gls{lpdp} calculates a normalization factor proportional to an estimate of its marginal density \(p(\mathbf{x}_S)\).
The normalization factor is given by the denominator
\begin{equation*}
    \mathcal{K}_{\mathbf{x}_S} =
    \sum_{i=1}^{N} K_{\mathbf{H}_S}(\mathbf{x}_S, \mathbf{x}_S^{(i)})
    \approx
    N p( \mathbf{x}_S )
    \enspace ,
\end{equation*}
which can be used as a reliability reference.
In sparse regions this factor will have low values indicating that the estimate rests on few instances.

Intuitively, \gls{lpdp} is a weighted version of \gls{pdp} where each \(\hat{f}(\mathbf{x}_S, \mathbf{x}_C^{(i)})\) value has a weight, given by the kernel function $K_{\mathbf{H}_S}$, which quantifies how close the evaluated point \((\mathbf{x}_S,\mathbf{x}_C^{(i)})\) is to the real instance \(\mathbf{x}^{(i)}\) in the dataset.
In order to keep the same nomenclature, we call these weighted lines \gls{lice}.
Equation~\eqref{eq:def:lpdp} has the form of the Nadaraya--Watson kernel regression estimator~\citep{nadaraya1964,watson1964}, with predicted values instead of real ones.
Note, however, that \gls{lpdp} always averages predictions of the model, not observed responses, since it aims to explain the model rather than to solve the regression problem.

\gls{lpdp} answers the same question as \gls{pdp}, the expected output of the model for a given $\mathbf{x}_S$, but it estimates the conditional expectation~\eqref{eq:theory:expectancy:conditional} instead of the marginal one.
Hence, it does not rely on the independence assumption.
\Gls{ale}~\citep{apley2020} already addressed this issue, but \gls{ale} does not answer the same question, as it aims to explain the effect of the feature rather than the response.
\Gls{ale} answers the question ``How would the model react when feature \(\mathbf{X}_S\) changes?'',
while \gls{lpdp} answers a different one: ``What would the model predict for a given feature value \(\mathbf{x}_S\)?''.
Since it follows the data distribution, \gls{lpdp} shows the joint response of $\mathbf{X}_S$ and of the features correlated with it; when the goal is to isolate the effect of $\mathbf{X}_S$ alone, \gls{ale} is more suitable.
It is worth mentioning that this \gls{kde} approach could also be applied to study feature effects.
This is a research line that we will explore in future work.


The last consideration regarding \gls{lpdp} is setting the kernel function and its bandwidth.
This can be crucial for the quality of the explanations:
selecting a too wide bandwidth will lead to problems with correlated data, whereas a too narrow one will generate abrupt, overfitted results.
Although the data distribution may affect the choice of kernel, we propose the Gaussian one as the default, which provides sensible explanations in the problems considered.
This kernel is defined as
\begin{equation*}
    K_{\mathbf{H}}(\mathbf{x}, \mathbf{x}') =
    \left(\det{\mathbf{H}}\right)^{-1/2} (2\pi)^{-|S|/2} \exp{\left(-\frac{1}{2} (\mathbf{x} - \mathbf{x}')^T \mathbf{H}^{-1} (\mathbf{x} - \mathbf{x}')\right)}
    \enspace ,
\end{equation*}
where \(\mathbf{H}\) denotes the bandwidth matrix.
For the bandwidth matrix, Silverman's diagonal bandwidth matrix \citep{silverman1986,scott1992} is used as default value
\begin{equation*}
    h_i = \left(\frac{4}{(|S|+2)\,N}\right)^{\frac{1}{|S|+4}} \sigma_i , \qquad \mathbf{H}_{ii} = h_i^2
    \enspace ,
\end{equation*}
where $\sigma_i$ is the standard deviation of feature $i$, $\forall i \in S$.
In many situations, a single feature of interest is considered, $|S| = 1$, which leads to the scalar bandwidth
\begin{equation*}
    h =
    \Bigl( \frac{4}{3 N} \Bigr)^{\frac{1}{5}}  \sigma \approx
    1.06 \sigma N^{-\frac{1}{5}}
    \enspace .
\end{equation*}
Other choices are possible; a common one is to use the covariance matrix multiplied by the square of Silverman's factor.
In our experience, these alternatives have little or no effect on the final explanation.
Silverman's rule is a sensible default, but it is not optimal for every dataset.
Some cases may require optimization processes for bandwidth selection.

\begin{figure}[t]
    \centering
    \includegraphics[width=0.9\linewidth]{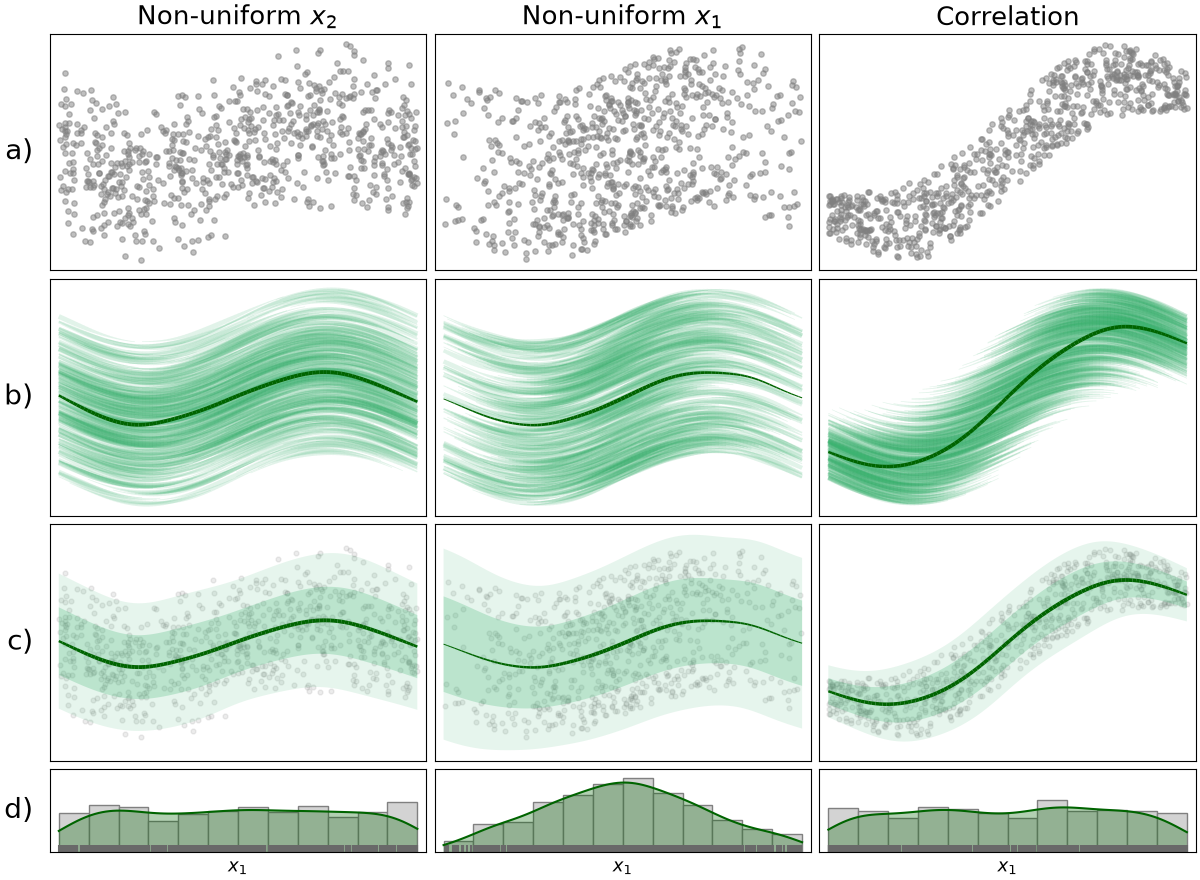}
    \caption{
    \gls{lpdp} explanations with non-uniform synthetic datasets for model $g$ defined in~\eqref{eq:exp:toy:f}:
    a) Predicted values from the model $g$ as a function of $X_1$.
    b) \gls{lice} curves (light green); \gls{lpdp} line (dark green).
    c) \gls{lpdp} line (dark green); one- and two-standard deviation areas (green).
    d) Histogram and normalization factor of the dataset distribution over the $X_1$ space.
    }
    \label{fig:toy:lpdp}
\end{figure}

The main hypothesis behind \gls{lpdp} is that the locality approximation using kernels will provide more reliable measures of $\mathbb{E}\left[\mathcal{Y}_{\mathbf{x}_S}\right]$ than those of \gls{pdp} and smoother curves than those of \gls{mpdp}.
This is illustrated in Figure~\ref{fig:toy:lpdp}, where the proposed \gls{lpdp} technique is applied to the toy model and datasets previously defined.
Two additions should be noted in this figure with respect to the state-of-the-art methods.
First, $\mathcal{K}_{\mathbf{x}_S}$, the normalization factor, has been included in the graphical representation by modifying the width of the line of \gls{lpdp}, and by adding the normalization factor to the $\mathbf{X}_S$ representation in row d);
this represents a relative reliability or confidence for the different values of $\mathbf{X}_S$: regions with more data (thicker line) are more reliable than sparse ones (thinner line).
Second, a shaded area of one and two weighted standard deviations shows how the predictions deviate from the average (the \gls{lpdp} line), which helps to interpret the distribution $\mathcal{Y}_{\mathbf{x}_S}$.
In the second column, the underrepresented space shows a thinner line. This, together with the normalization factor representation in row d), indicates that some regions of the explanation are less reliable, or at least they are based on fewer instances.
Finally, the third column shows how \gls{lpdp} closely adapts to the real distribution $\mathcal{Y}_{\mathbf{x}_S}$ without overfitting or losing the smoothness of the line.

\begin{figure}[btp]
    \centering
    \includegraphics[width=0.9\linewidth]{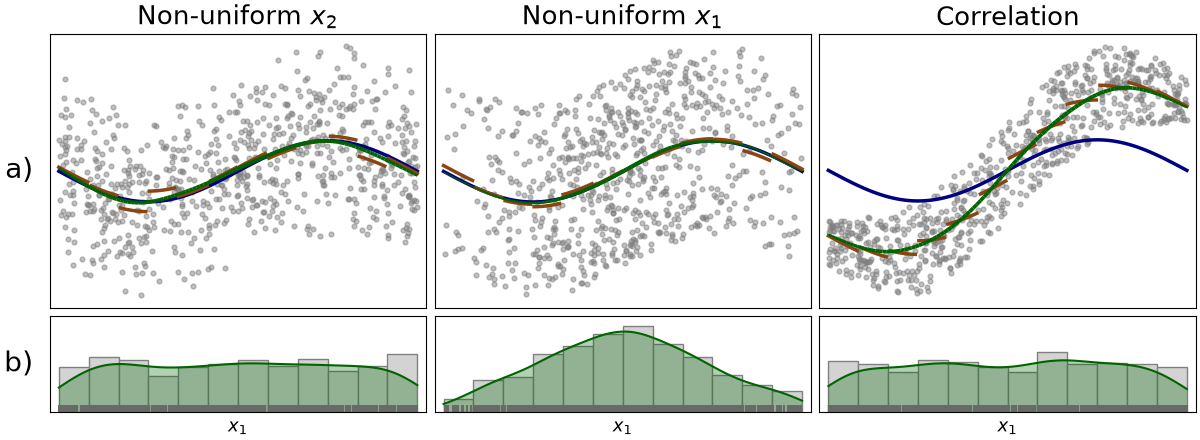}
    \caption{
    Comparison of \gls{pdp}, \gls{mpdp} and \gls{lpdp}.
    a) \gls{pdp} (blue), \gls{mpdp} (brown) and \gls{lpdp} (green).
    b) Histogram and normalization factor of the dataset distribution over the $X_1$ space.
    }
    \label{fig:toy:all}
\end{figure}

Figure~\ref{fig:toy:all} shows a comparison between \gls{pdp}, \gls{mpdp} and the proposed technique \gls{lpdp}, for the same datasets.
We can see that \gls{lpdp} is smoother than \gls{mpdp}, and more accurate than \gls{pdp}.
Furthermore, it enriches the explanation with the distribution's standard deviation and a visual confidence measure.

In addition to the \gls{lpdp} proposal, more extensions are proposed in this paper: explainability of classification problems and support for categorical features.
These extensions can be applied to \gls{pdp} as well.

First, we propose the application of these methods to classification problems with \(\kappa\) classes \(c_k\), for \(k = 1, \dotsc, \kappa\).
This extension adapts the visualization of regression tasks of \gls{lpdp} (or \gls{pdp})  to classification predictions.
Let \(\hat{f}_{c_k}(\mathbf{x})\) denote the probability predicted for class \(c_k\), so that \(\sum_{k=1}^{\kappa} \hat{f}_{c_k}(\mathbf{x}) = 1\).
In particular, let $\mtlpdp_{\hat{f}_{c_k},S}(\mathbf{x}_S)$ be the expected probability that model $\hat{f}_{c_k}$ assigns to class $c_k$ when the features $\mathbf{X}_S$ take the values $\mathbf{x}_S$
\begin{equation}
    \label{eq:lpdp:classification}
    \mtlpdp_{\hat{f}_{c_k},S}(\mathbf{x}_S) =
    \frac{1}{\mathcal{K}_{\mathbf{x}_S}} \sum_{i=1}^{N} \hat{f}_{c_k}(\mathbf{x}_S, \mathbf{x}_C^{(i)}) \cdot K_{\mathbf{H}_S}(\mathbf{x}_S, \mathbf{x}_S^{(i)})
    \enspace .
\end{equation}
Since the predicted probabilities given by the model for a specific instance sum up to 1, $\sum_{k = 1}^\kappa \hat{f}_{c_k}(\mathbf{x}) = 1$,
the \gls{lpdp} values of all classes also sum to 1
\begin{align*}
    \sum_{k = 1}^\kappa \mtlpdp_{\hat{f}_{c_k},S}(\mathbf{x}_S)
    &= \sum_{k = 1}^\kappa \left( \frac{1}{\mathcal{K}_{\mathbf{x}_S}} \sum_{i=1}^{N} \hat{f}_{c_k}(\mathbf{x}_S, \mathbf{x}_C^{(i)}) \cdot K_{\mathbf{H}_S}(\mathbf{x}_S, \mathbf{x}_S^{(i)}) \right) \\
    &= \frac{1}{\mathcal{K}_{\mathbf{x}_S}} \sum_{i=1}^{N} \left( K_{\mathbf{H}_S}(\mathbf{x}_S, \mathbf{x}_S^{(i)}) \sum_{k = 1}^\kappa  \hat{f}_{c_k}(\mathbf{x}_S, \mathbf{x}_C^{(i)}) \right) = 1
    \enspace .
\end{align*}
Hence, the $\mtlpdp_{\hat{f}_{c_k},S}(\mathbf{x}_S)$ values for each class $c_k$ can be plotted as a group of stacked areas of height 1, as in the effect displays of \citet{fox2006}.

\begin{figure}[t]
    \centering
    \includegraphics[width=0.9\linewidth]{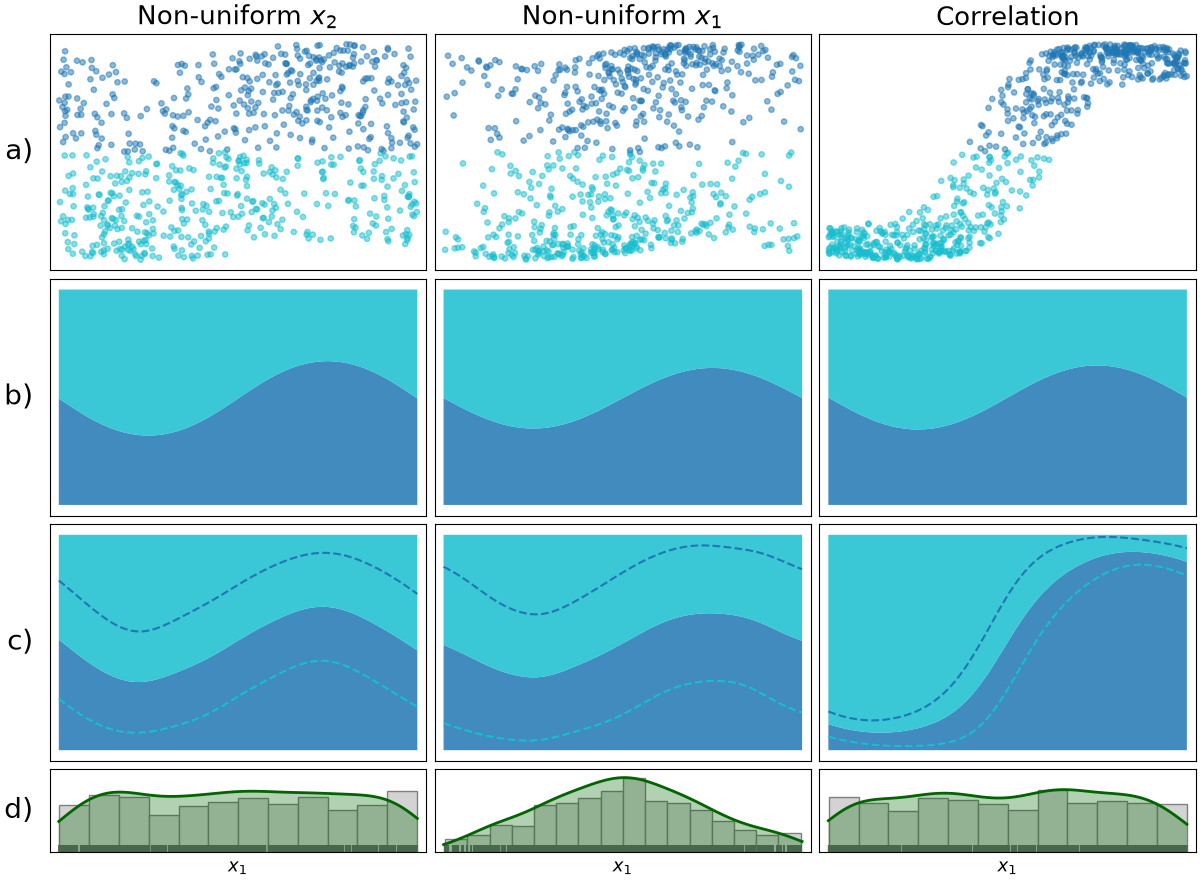}
    \caption{
    Comparison between \gls{pdp} and \gls{lpdp} for the classification problem with non-uniform synthetic datasets for model $g_c$ defined in~\eqref{eq:exp:toy:g:class}:
    a) Class prediction for each data instance.
    b) \gls{pdp}.
    c) \gls{lpdp} and standard deviation.
    d) Histogram and normalization factor of the dataset distribution over the $X_1$ space.
    }
    \label{fig:toy:class}
\end{figure}

In binary classification problems, the standard deviation around the mean can also be visualized, since it is the same for both classes.
However, for three or more classes this leads to cluttered plots of little use as an interpretability tool.
As an illustration, this method is applied to the toy example given in~\eqref{eq:exp:toy:f}, converted into a classification problem
\begin{equation*}
    y =
    \begin{cases}
        1 & \text{if } g(x_1,x_2) > 0 \enspace \\
        0 & \text{otherwise} \enspace
    \end{cases}
\end{equation*}
and using the probability model
\begin{equation}
    \label{eq:exp:toy:g:class}
    g_c(x_1, x_2) =
    s (g(x_1, x_2)) =
    s \left( \sin(x_1) + x_2  \right)
    \enspace ,
\end{equation}
where $s(\cdot)$ is the sigmoid function.
The data are generated using the same three data distributions shown in previous figures.
The results of applying this visualization are shown in Figure~\ref{fig:toy:class}, which reveals the following:
\begin{itemize}
    \item Row a) shows the data points using dark (light) blue for the positive (negative) class.
    It can be observed that, in this case, for the uncorrelated scenarios (first and second columns), the proportion of each class changes only moderately along the feature \(\mathbf{X}_S = \{X_1\}\).
    However, for highly correlated features, the probability of the positive class depends strongly on \(X_1\).

    \item Row b) represents the \gls{pdp} explanation as the expected predicted probability of class $c_k$ for a given $x_1$.
    As we have already discussed, this result is not affected by the different data distributions proposed for this example, producing almost identical results for the three configurations.

    \item Row c) shows the results of \gls{lpdp}.
    This technique does provide a more accurate estimate of the distribution of the predicted class, along with a standard deviation value,
    and a reliability measure of the prediction for each $\mathbf{X}_S$ shown by the height of the distribution area in row d).
\end{itemize}

Another extension proposed in the present paper is the support for categorical features.
For that, \gls{dkde}~\citep{aitchison1976} is applied to categorical features in order to measure weights for \gls{lpdp}.
\begin{equation}
    \label{eq:lpdp:cat}
    K(x_S, x_S^{(i)}) =
    \begin{cases}
        1-\lambda & \text{if } x_S = x_S^{(i)} \\
        \frac{\lambda}{(\gamma-1)} & \text{otherwise } ,
    \end{cases}
    \enspace
\end{equation}
where $\gamma$ is the number of categories in feature $S$,
and \(\lambda\) is a hyperparameter that smooths the differences between categories.
Setting \(\lambda=0\) uses only the instances with the same category as \(x_S\) (equivalent to a Kronecker \(\delta\)), while \(\lambda=\frac{\gamma-1}{\gamma}\) generates a uniform distribution (equivalent to \gls{pdp}).
Our proposal is to visualize \gls{lpdp} as a violin plot for each of the categories \(x_S\) in \(X_S\), for each class \(c_k\).
Each violin would show the distribution of the prediction of \(\hat{f}_{c_k}(x_S)\) for the category \(x_S\) for the class \(c_k\).
The selection of \(\lambda\) requires domain knowledge or an optimization process.

Lastly, we propose a final small variation for the kernel that allows these methods to be applied to cyclical features.
For simplicity, this variation is defined when applied to one feature: \(|S|=1\).
For cyclical features, such as an angle, a standard kernel ignores that both ends of the range are close, so \gls{lpdp} would show lower reliability near the limits of the range, where \(x_S\) has fewer neighbors.
For this kind of feature, a cyclical kernel could be used in order to model this feature.
The kernel value is calculated as
\begin{equation}
   \label{eq:cyclical}
   K(x_S,x_S^{(i)}) =
   \tilde{K}\left( \min\Big( \big(x_S - x_S^{(i)}\big)\bmod P ,\;
   \big(x_S^{(i)} - x_S\big) \bmod P\Big) \right)
   \enspace ,
\end{equation}
where $P$ is the period of the feature (for an angle in radians: \(P=2\pi\)), and \(\tilde{K}\) is a kernel written as a function of the distance between its inputs (for instance, the Gaussian kernel).

\section{Experiments}
\label{sec:experiments}

In this section, a comparison between \gls{pdp} and \gls{lpdp} over two commonly used datasets is carried out.
In particular, we will use \gls{ml} models to illustrate the reliability of the proposed method and the importance of measuring the distribution rather than only its expected value, and to compare its results with current standard methods.
Note that, unlike the previous synthetic examples, these experiments are conducted with real trained \gls{ml} models, so the function $\hat{f}$ is now presumably complex and not necessarily continuous.
\footnote{The visualizations shown along this paper are drawn with the \texttt{fgx} Python library, version 1.0.0. All the datasets, models and experiments can be replicated with the following Python notebook: \url{https://github.com/jparisu/fgx/blob/v1.0.0/resources/lpdp_paper_experiments.ipynb}.}


The first problem tackled is the \texttt{bike-sharing} regression dataset 
in the version of \citet{molnar2025},
which is a common dataset used to show the inner workings of explainability methods.
This is an interesting regression task as it shows a real-world scenario where the data distribution is highly non-uniform and the features are correlated.
In this dataset, the objective is to predict the number of bikes that are going to be rented daily based on \num{11} features related to weather and season, such as temperature (\texttt{temp}), humidity (\texttt{hum}), wind speed (\texttt{windspeed}), month (\texttt{mnth}) and year (\texttt{yr}).
The dataset contains daily information for a two-year period.
A \texttt{RandomForestRegressor} model from \textit{scikit-learn}~\citep{scikit-learn} was trained over $2/3$ of the dataset with \num{90} trees and a maximum depth of \num{12}.
These hyperparameters were selected by 5-fold \gls{cv}.
The determination coefficient of the model on the test partition is \(R^2 = \num{0.851}\).
No preprocessing of the features is required for this kind of estimator.

\begin{figure}[htb]
    \centering
    \includegraphics[width=0.9\linewidth]{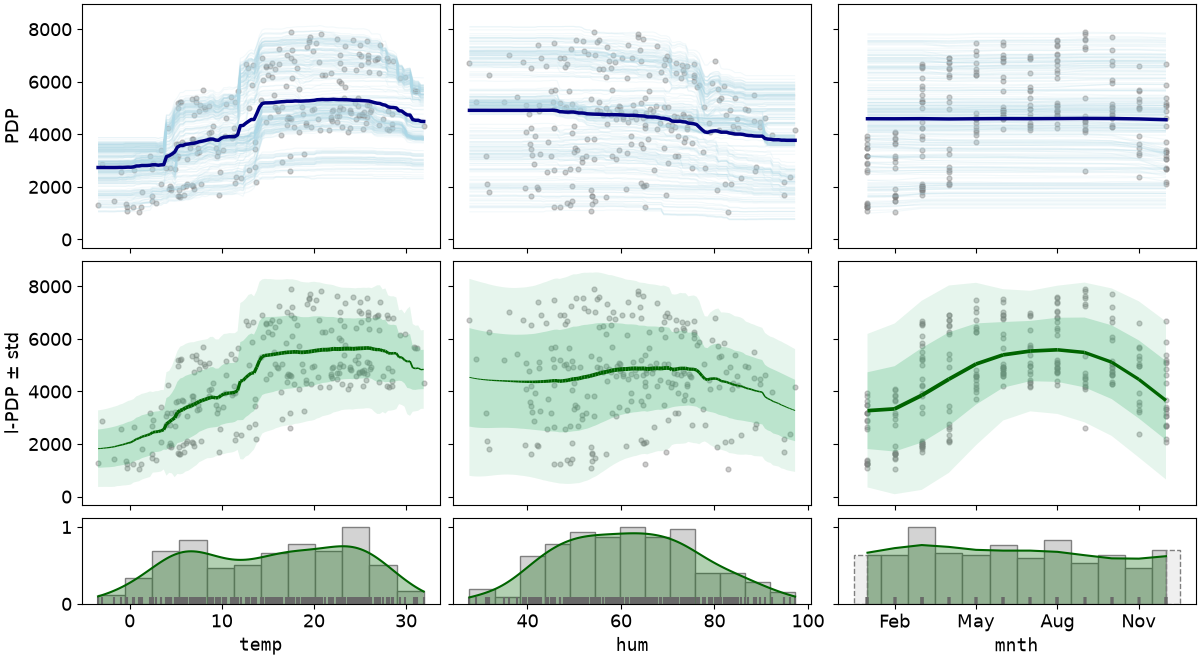}
    \caption{
    Feature response explanations for the \texttt{bike-sharing} dataset. From left to right: explanations for temperature, humidity and month. From top to bottom: predicted values along with \gls{pdp} (blue) and \gls{ice} (light blue) curves; \gls{lpdp} (green) lines and standard deviation of the distribution for each $\mathbf{x}_S$ value; and the distribution of the dataset along the $\mathbf{X}_S$ space.
    }
    \label{fig:bikes}
\end{figure}

For visualization purposes, three features were selected to explain the model due to their relevance in the prediction and to the relation between them: temperature (\texttt{temp}), humidity (\texttt{hum}) and month (\texttt{mnth}).
The visualization uses data instances from the test partition.
Figure~\ref{fig:bikes} presents the results for the selected explanation techniques and features (further details in figure caption).
From this figure it can be seen that \gls{pdp} and \gls{lpdp} produce a similar explanation for the \texttt{temp} feature.
This is because, for a fixed temperature, the prediction varies little with respect to the other features, so weighting the instances (\gls{lpdp}) or not (\gls{pdp}) gives similar averages.
However, in low-density regions (low temperatures), \gls{pdp} overestimates the predicted values, as most predictions lie below the line.
It can be seen, in the detail of the \gls{ice} lines, that the lines corresponding to high-temperature instances affect the \gls{pdp} estimate for lower temperatures. 
However, \gls{lpdp} also fits the real trend in those underrepresented regions.

In the second column, the explanations for feature \texttt{hum} are shown.
Again, \gls{pdp} and \gls{lpdp} follow the same trend, but they differ at low and very high humidity values, which also correspond to underrepresented regions with low confidence (see third row).
This information is also visualized with \gls{lpdp} as a vanishing line, while \gls{pdp} is unable to represent this lack of data.
Once again, \gls{pdp} gives the false appearance that the whole feature space is equally distributed.

Finally, for the explanations of feature \texttt{mnth} (month),
\gls{pdp} fails to generate reliable explanations due to the high correlation between features \texttt{mnth} and \texttt{temp}.
The prediction of the model heavily decreases for the first and last months of the year (winter and hence low temperature).
However, \gls{pdp} gives the false impression that the selection of the values of this feature does not affect the prediction outcome of the model.
On the other hand, \gls{lpdp} is able to correctly represent the trend of the predicted values over the different months.
A cyclical kernel has been used in order to model this feature using~\eqref{eq:cyclical}, so that December and January are at distance 1.


Next, the \texttt{penguins}~\citep{horst2020} 
classification problem is tackled.
This dataset is composed of \num{342} data instances related to penguin populations of \num{3} different species.
The problem consists in distinguishing the species of each penguin using features such as body characteristics or island of origin.
In this dataset, there are several features highly correlated with the class.
For instance, \texttt{island} strongly separates different classes, as on \texttt{Torgersen} island only \texttt{Adelie} penguins are observed.
For the experiments, a \texttt{RandomForestClassifier} model from \textit{scikit-learn}~\citep{scikit-learn} was trained with \num{20} trees and a maximum depth of \num{5},
selected by 5-fold \gls{cv}.
The final model, trained on $1/2$ of the dataset, has an accuracy of \num{0.988} on the test partition.
The categorical feature \texttt{island} is encoded as integer codes, since \textit{scikit-learn} forests split natively on categorical features only for regression and binary classification.

\begin{figure}[htb]
    \centering
    \includegraphics[width=0.9\linewidth]{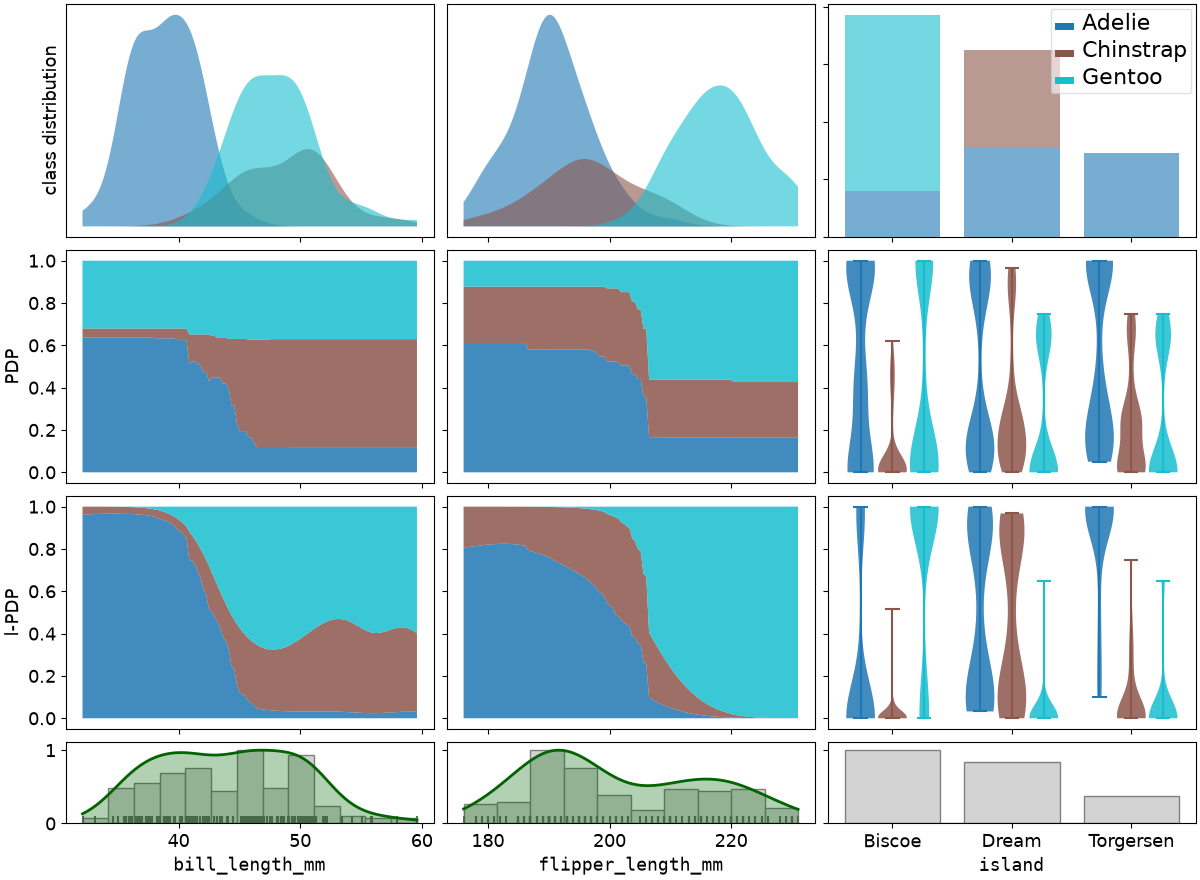}
    \caption{
    Comparison between \gls{pdp} and \gls{lpdp} for the \texttt{penguins} dataset.
    From left to right: explanations for bill length, flipper length and island. From top to bottom: Distribution of the model prediction of the classes, regarding feature value; \gls{pdp} for classification; \gls{lpdp} for classification; histogram and normalization factor of the dataset distribution over feature space.
    }
    \label{fig:penguins}
\end{figure}

Figure~\ref{fig:penguins} shows feature response techniques \gls{lpdp} and \gls{pdp} using stacked area plots (and violin plots for the categorical feature) that show the probability for each class to be predicted depending on $\mathbf{X}_S$, using~\eqref{eq:lpdp:classification}.
Only instances in the test partition are used for the visualization.
Three relevant features are selected to explain the model prediction: \texttt{bill\_length\_mm} (first column), \texttt{flipper\_length\_mm} (second column) and \texttt{island} (third column).
The first row shows the class distribution of the model predictions for each of the selected features. The second and third rows show the explainability given by \gls{pdp} and \gls{lpdp}, respectively. The bottom row shows the distribution of the data, which also represents the reliability of the explanations of \gls{lpdp}.

For \gls{pdp} (second row), it can be observed that the probability of classifying an instance as \texttt{Gentoo} is approximately constant for feature \texttt{bill\_length\_mm} (and not negligible for all the range of feature \texttt{flipper\_length\_mm}).
However, the probability of finding a \texttt{Gentoo} for low values of variables \texttt{bill\_length\_mm} or \texttt{flipper\_length\_mm} is negligible (see first row).
In the dataset, due to feature correlation, there are no instances with certain combinations of attributes, such as small \texttt{bill\_length\_mm} and big \texttt{flipper\_length\_mm}.
However, \gls{pdp} calculates the individual expectations without considering this fact, leading to unrealistic expectations.
On the other hand, the \gls{lpdp} results in the third row show a distribution much closer to the actual predictions of the dataset.

Finally, in the last column we apply \gls{dkde} to the categorical feature \texttt{island} using the expression~\eqref{eq:lpdp:cat}.
For this example, $\lambda$ was set to \num{0.1} \((\gamma = 3\) \texttt{islands}), allowing every instance to be taken into account on other islands, but weighting those unrealistic instances \(\frac{1-0.1}{0.1/2}=18\) times less than realistic ones.
This value has been taken as it produces reasonable results for the analyzed dataset.
As a result, it can be observed that the distributions for each class and category highly differ from the ones calculated by \gls{pdp}.
Moreover, the predictions of \gls{lpdp}  are much closer to the ones produced by the model under the given data distribution.

Similar experiments have been conducted with \gls{mlp} and \gls{knn}, in which very similar results are obtained for both \texttt{bike-sharing} and \texttt{penguins} datasets.
Results can be seen in Appendix~\ref{sec:appendix:models}.

\section{Conclusions}
\label{sec:conclusions}
This article presents \gls{lpdp}, a novel post-hoc explainability tool that generates reliable estimations of the output distribution of \gls{ml} models with respect to a given set of features of interest.

The proposed method provides estimates of the model output in a wide variety of scenarios, including correlated input features, which is the main limitation of existing methods such as \gls{pdp}. These accurate estimates are achieved by leveraging locality through \acrlong{kde}, which is used to weight instances by their proximity to the local estimating point.

Further contributions of the proposed interpretability tool include:
\begin{enumerate*}[label=(\arabic*)]
    \item a visual description of the variance of the output distribution by shading one and two standard deviations;
    \item addition of visual cues to understand the reliability of the estimations by, first, drawing a line whose thickness depends on the data density (thinner lines indicating lower reliability) and, second, showing the data distribution of the  instances along the feature of interest;
    \item an extension for the interpretability of classification tasks that could also be applied to existing methods such as \gls{pdp}; and
    \item an extension to categorical attributes (also applicable to existing methods).
\end{enumerate*}

\acks{
The authors acknowledge financial support from projects PID2022-139856NB-I00 and PID2025-167768NB-I00 funded by MICIU / AEI / 10.13039/501100011033 / FEDER, UE, and project IDEA-CM (TEC-2024/COM-89) from the Autonomous Community of Madrid and from the ELLIS Unit Madrid.
The authors declare no competing interests.
}


\newpage

\appendix


\section{PDP from KDE}
\label{sec:appendix:pdp_as_kde}

In this appendix, it is shown that the \acrlong{pdp} method can be derived from the \acrlong{kde} approximation.
Consider the conditional expectation \eqref{eq:theory:expectancy:conditional}
\begin{equation*}
    \mathbb{E}[\mathcal{Y}_{\mathbf{x}_S}]
    =
    \int_{\mathbf{X}_C} \hat{f}(\mathbf{x}_S, \mathbf{x}_C) p(\mathbf{x}_C \mid \mathbf{x}_S) \enspace d\mathbf{x}_C
    \enspace .
\end{equation*}
Using a product kernel between \(S\) and \(C\):
\begin{equation*}
    K_{\mathbf{H}}(\mathbf{x}, \mathbf{x}^{(i)})
    =
    K_{\mathbf{H}_C}(\mathbf{x}_C, \mathbf{x}_C^{(i)}) \cdot K_{\mathbf{H}_S}(\mathbf{x}_S, \mathbf{x}_S^{(i)})
    \enspace ,
\end{equation*}
the probability density can be approximated with \gls{kde} as:
\begin{equation*}
    p(\mathbf{x}_C \mid \mathbf{x}_S)
    =
    \frac{p(\mathbf{x}_C, \mathbf{x}_S)}{p(\mathbf{x}_S)}
    \approx
    \frac{ \sum_{i=1}^{N} K_{\mathbf{H}_C}(\mathbf{x}_C, \mathbf{x}_C^{(i)}) \cdot K_{\mathbf{H}_S}(\mathbf{x}_S, \mathbf{x}_S^{(i)}) } { \sum_{i=1}^{N} K_{\mathbf{H}_S}(\mathbf{x}_S, \mathbf{x}_S^{(i)}) }
    \enspace .
\end{equation*}
The approximation of \gls{pdp} for the numeric integral over the data instances is equivalent to setting \(K_{\mathbf{H}_C} = \delta\):
\begin{equation*}
    \int_{\mathbf{X}_C} \hat{f}(\mathbf{x}_S, \mathbf{x}_C) \frac{ \sum_{i=1}^{N} \delta(\mathbf{x}_C, \mathbf{x}_C^{(i)}) \cdot K_{\mathbf{H}_S}(\mathbf{x}_S, \mathbf{x}_S^{(i)}) }{ \sum_{i=1}^{N} K_{\mathbf{H}_S}(\mathbf{x}_S, \mathbf{x}_S^{(i)})} \enspace d\mathbf{x}_C
    =
    \frac{ \sum_{i=1}^{N} \hat{f}(\mathbf{x}_S, \mathbf{x}_C^{(i)}) \cdot K_{\mathbf{H}_S}(\mathbf{x}_S, \mathbf{x}_S^{(i)}) }{ \sum_{i=1}^{N} K_{\mathbf{H}_S}(\mathbf{x}_S, \mathbf{x}_S^{(i)}) }
    \enspace .
\end{equation*}
For a uniform kernel and a wide enough bandwidth $\mathbf{H}_S$, all weights tend to a constant value \(\tilde{k}\) for every \(\mathbf{x}_S\), which simplifies the equation to:
\begin{equation*}
    \frac{ \sum_{i=1}^{N} \hat{f}(\mathbf{x}_S, \mathbf{x}_C^{(i)}) \cdot K_{\mathbf{H}_S}(\mathbf{x}_S, \mathbf{x}_S^{(i)}) }{ \sum_{i=1}^{N} K_{\mathbf{H}_S}(\mathbf{x}_S, \mathbf{x}_S^{(i)}) }
    =
    \frac{ \sum_{i=1}^{N} \hat{f}(\mathbf{x}_S, \mathbf{x}_C^{(i)}) \cdot \tilde{k} }{ \sum_{i=1}^{N} \tilde{k} }
    =
    \frac{1}{N} \sum_{i=1}^{N} \hat{f}(\mathbf{x}_S, \mathbf{x}_C^{(i)})
    \enspace ,
\end{equation*}
which is the original \gls{pdp} definition \eqref{eq:practice:pdp}.
Hence, \gls{pdp} is \gls{lpdp} with an infinitely wide kernel on $S$.

\newpage

\section{Explanations for Different Models}
\label{sec:appendix:models}

\begin{figure}[htbp]
    \centering
    \includegraphics[width=0.85\linewidth]{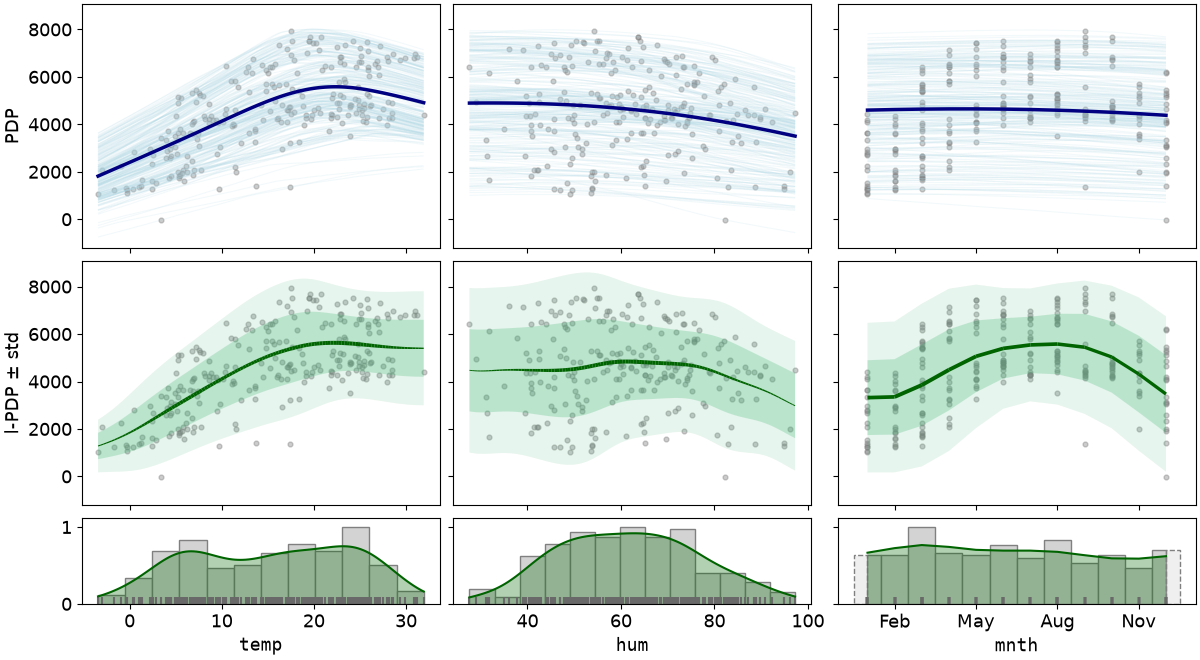}
    \caption{
    Feature response explanations for the \texttt{bike-sharing} dataset with an \gls{mlp} model.}
    \label{fig:bikes:mlp}
\end{figure}

\begin{figure}[htbp]
    \centering
    \includegraphics[width=0.85\linewidth]{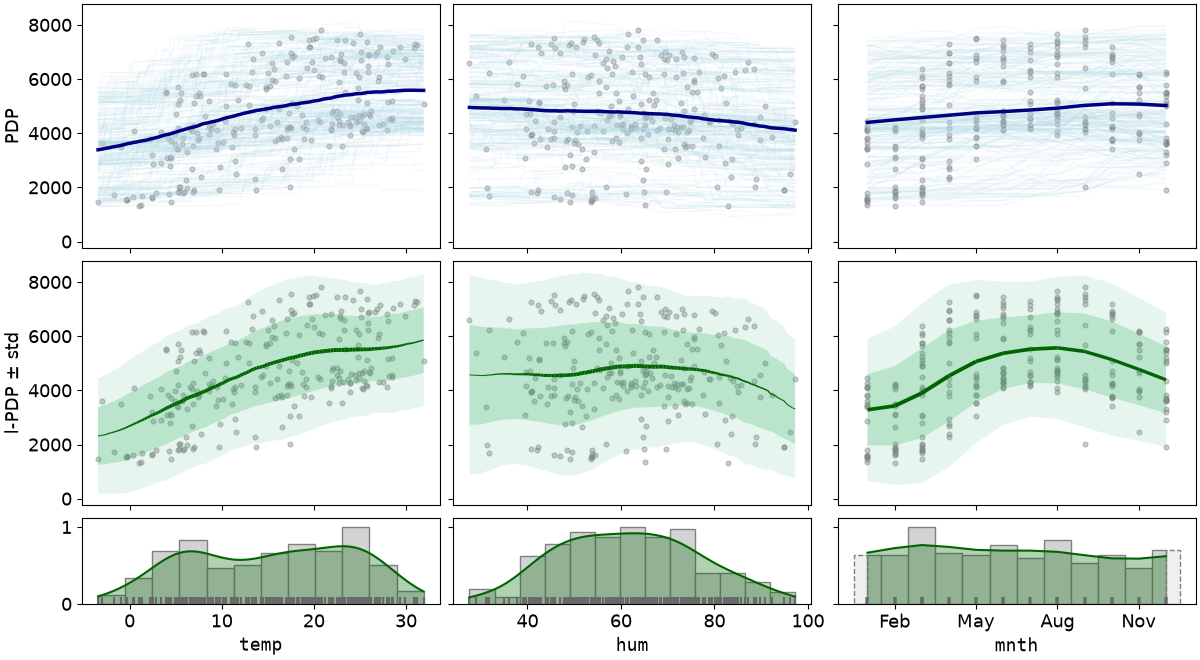}
    \caption{
    Feature response explanations for the \texttt{bike-sharing} dataset with a \gls{knn} model.}
    \label{fig:bikes:knn}
\end{figure}

\begin{figure}[htbp]
    \centering
    \includegraphics[width=0.85\linewidth]{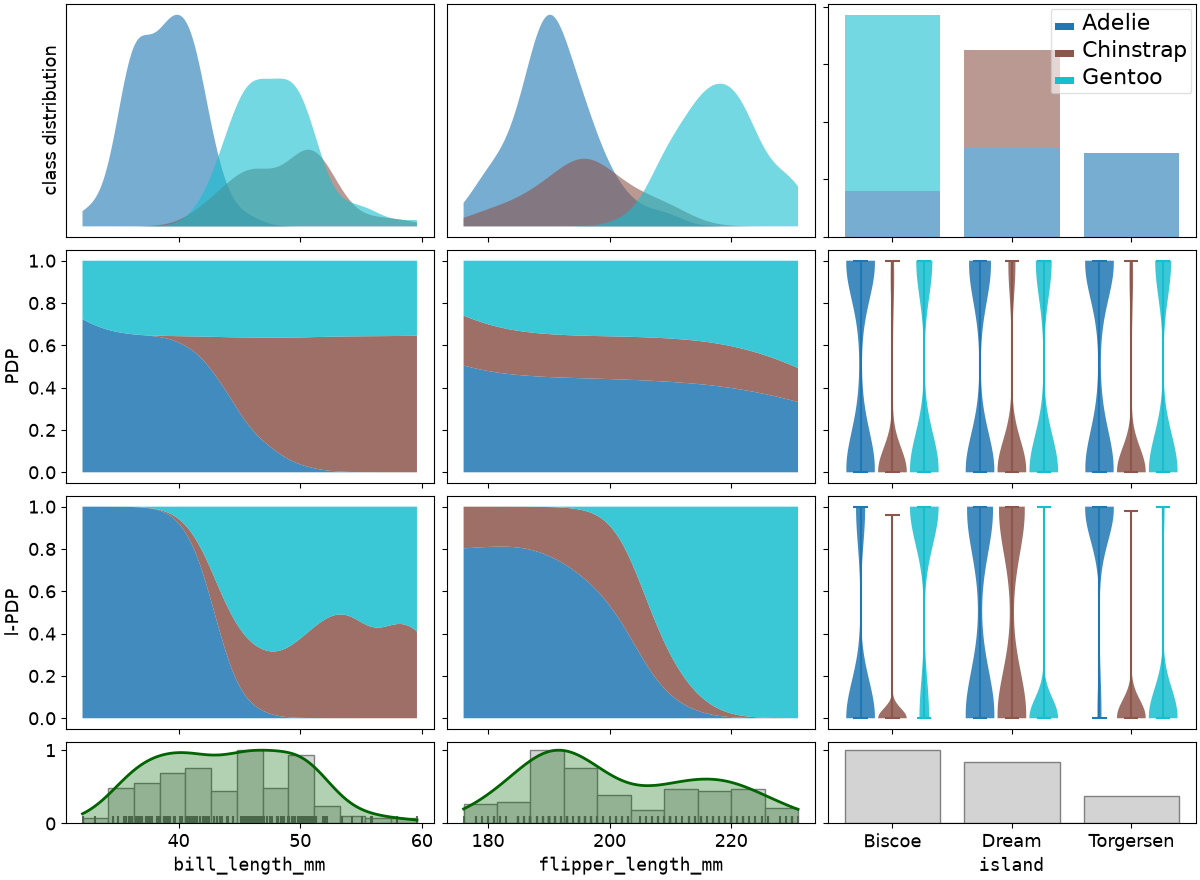}
    \caption{
    Feature response explanations for the \texttt{penguins} dataset with an \gls{mlp} model.}
    \label{fig:penguins:mlp}
\end{figure}

\begin{figure}[htbp]
    \centering
    \includegraphics[width=0.85\linewidth]{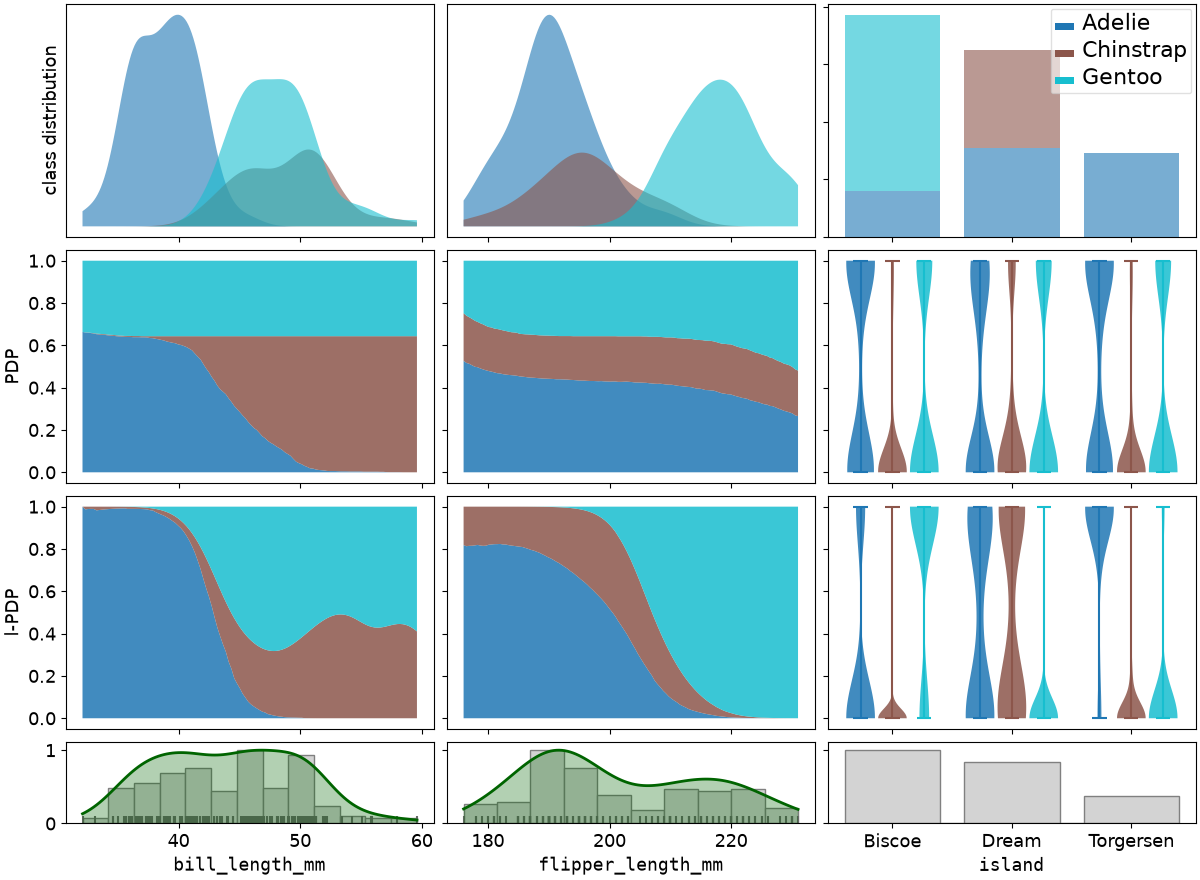}
    \caption{
    Feature response explanations for the \texttt{penguins} dataset with a \gls{knn} model.}
    \label{fig:penguins:knn}
\end{figure}

During the research, several models have been tested in order to compare different visualizations and results between \gls{pdp} and \gls{lpdp}.
In the following figures, we present the same experiments presented in Section~\ref{sec:experiments} but using different \gls{ml} models such as \gls{mlp} (Figures~\ref{fig:bikes:mlp} and \ref{fig:penguins:mlp}) and a \gls{knn} model (Figures~\ref{fig:bikes:knn} and \ref{fig:penguins:knn}).

\begin{itemize}

\item For Figure~\ref{fig:bikes:mlp}, an \texttt{MLPRegressor} model was trained over $2/3$ of the dataset with two hidden layers of \num{128} and \num{64} neurons and an \(L2\) penalty of $\alpha = \num{1}$.
The categorical features are one-hot encoded, and the numerical features and the target are standardized.
The determination coefficient of the model on the test partition is \(R^2 = \num{0.874}\).

\item For Figure~\ref{fig:bikes:knn}, a \texttt{KNeighborsRegressor} model was trained over $2/3$ of the dataset with \num{5} neighbors weighted by their distance.
The categorical features are one-hot encoded and the numerical features are standardized.
The determination coefficient of the model on the test partition is \(R^2 = \num{0.735}\).

\item For Figure~\ref{fig:penguins:mlp}, an \texttt{MLPClassifier} model was trained on $1/2$ of the dataset with two hidden layers of \num{128} and \num{64} neurons and an \(L2\) penalty of $\alpha = \num{0.01}$.
The categorical feature \texttt{island} is one-hot encoded and the numerical features are standardized.
The model has an accuracy of \num{1.000} on the test partition.

\item For Figure~\ref{fig:penguins:knn}, a \texttt{KNeighborsClassifier} model was trained on $1/2$ of the dataset with \num{10} neighbors of uniform weight.
The categorical feature \texttt{island} is one-hot encoded and the numerical features are standardized.
The model has an accuracy of \num{0.988} on the test partition.

\end{itemize}

\clearpage

\clearpage

\bibliography{lpdp_jparis}

\end{document}